%% file: main.tex
\documentclass[conference]{IEEEtran}
\ifdefined\pdfminorversion\pdfminorversion=7\relax\fi
\IEEEoverridecommandlockouts
\usepackage{times,bm}
\usepackage[numbers]{natbib}
\usepackage{amsmath,amssymb}
\usepackage{graphicx}
\usepackage{tikz}
\usetikzlibrary{arrows.meta,positioning,fit}
\usepackage{booktabs}
\usepackage{xcolor}
\usepackage[skins]{tcolorbox}
\usepackage[bookmarks=true,hidelinks]{hyperref}
\usepackage{amsthm}

\definecolor{hypothesisblue}{HTML}{244C69}
\newtcolorbox{hypothesisbox}{
  enhanced,
  colback=hypothesisblue!4!white,
  colframe=hypothesisblue!30!white,
  boxrule=0.4pt, arc=1.2mm,
  borderline west={1.6pt}{0pt}{hypothesisblue},
  left=7pt, right=7pt, top=6pt, bottom=6pt,
  before skip=7pt, after skip=7pt
}

\hypersetup{
  pdftitle={ChainSDP: A GPU Interior-Point Solver for Certifiable Trajectory Optimization},
  pdfauthor={},
  pdfsubject={Anonymous submission to Robotics: Science and Systems},
  pdfkeywords={robot planning, sum of squares, semidefinite programming, interior-point methods, GPU}
}

\newcommand{\chainsdp}{ChainSDP}

\newtheorem{proposition}{Proposition}

\begin{document}
\title{ChainSDP: A GPU Interior-Point Solver\\for Certifiable Trajectory Optimization}
\author{%
\IEEEauthorblockN{%
Yicheng Huang$^{1,*}$\quad
Hongpei Li$^{2,*}$\quad
Shucheng Kang$^{3}$\quad
Dongdong Ge$^{4}$\quad
Huikang Liu$^{4}$\quad
Heng Yang$^{3,\dagger}$
\thanks{$^{1}$\,Shanghai University of Finance and Economics.}%
\thanks{$^{2}$\,Northwestern University.}%
\thanks{$^{3}$\,Harvard University.}%
\thanks{$^{4}$\,Cardinal Operations.}%
\thanks{$^{1}$\,\href{mailto:ychuang@stu.sufe.edu.cn}
{ychuang@stu.sufe.edu.cn}\quad
$^{2}$\,\href{mailto:hongpei.li@u.northwestern.edu}
{hongpei.li@u.northwestern.edu}}%
\thanks{$^{*}$\,The first two authors co-lead the project
and are listed alphabetically by surname.\quad
$^{\dagger}$\,Corresponding author.}%
}}
\maketitle
\pagestyle{empty}
\thispagestyle{empty}

\begin{abstract}
Moment and sum-of-squares (SOS) relaxations provide a route to
certifiable trajectory optimization, but the resulting semidefinite
programs (SDPs) remain expensive to solve.
GPU first-order solvers exploit temporal sparsity but often reach
only moderate accuracy.
We investigate the hypothesis that the same chain structure enables
GPU acceleration of interior-point methods while retaining high
SDP solution accuracy.
We prove that eliminating stage interiors from the sparse Newton
base leaves a block-tridiagonal interface system with a global border.
For fixed local, interface, and border sizes and a fixed number of
right-hand sides, the structured Newton solve has $O(N)$ work and
$O(\log N)$ parallel depth for $N$ stages.
We develop \chainsdp{}, a GPU interior-point solver that implements this
structure through batched local elimination and parallel block
cyclic reduction.
Experiments on PushT, PushBox, and vehicle landing provide initial
evidence: \chainsdp{} achieves reported errors below $10^{-6}$ on all
eleven pushing instances, an $11.1\times$ runtime advantage over MOSEK
on the largest PushBox problem, and solves landing instances that
exceed MOSEK's memory budget.
\end{abstract}
\IEEEpeerreviewmaketitle

\section{Introduction}

Trajectory optimization selects state and control sequences to
optimize task performance under dynamics and physical constraints
\citep{kelly2017}.
Applications span legged locomotion
\citep{kuindersma2016optimization}, robotic manipulation
\citep{ratliff2009chomp,schulman2014trajopt}, autonomous driving
\citep{werling2010optimal}, and motion retargeting
\citep{liu2026grasp}.
Nonconvexity makes local solvers sensitive to initialization and
can lead to poor local minima or infeasible trajectories
\citep{kelly2017}.

For polynomial models, moment and sum-of-squares (SOS) relaxations
yield semidefinite programs (SDPs) that lower-bound the optimal cost
\citep{lasserre2001,parrilo2003}.
Their solutions initialize local refinement, whose feasible
trajectories give upper bounds; the gap between validated bounds
certifies suboptimality \citep{teng2023convex,strom2024}.
Sparse relaxations extend this approach to nonlinear dynamics and
contact-rich manipulation \citep{strom2024,spot2025}, but the resulting
SDPs remain expensive to solve.

\textbf{Related work.}
In STROM, \citet{strom2024} exploit the chain-like
correlative sparsity induced by Markov dynamics: each stage couples
the current state and control to the next state.
With stage-local costs and constraints, this pattern carries into
the SDP as local positive semidefinite (PSD) blocks linked by
shared-state moments.
Its cuADMM solver uses the alternating direction method of
multipliers (ADMM) with GPU-parallel PSD projections
\citep{strom2024,cuadmm2025}.
Scalability improves, but accuracy remains moderate, with
reported optimality residuals around
$10^{-3}$--$10^{-5}$ within practical budgets
\citep{strom2024,cuadmm2025}.

Interior-point methods (IPMs) can reach higher accuracy
\citep{nt1997}, but scaling and elimination can densify their Newton
systems even when the SDP coefficients are sparse
\citep{chordal2015}. We hypothesize that the temporal chain still
yields useful numerical structure:
\begin{hypothesisbox}
\emph{The chain-like sparsity of trajectory optimization induces
numerical structure in interior-point Newton systems that can be
exploited for GPU acceleration while retaining high SDP solution
accuracy.}
\end{hypothesisbox}

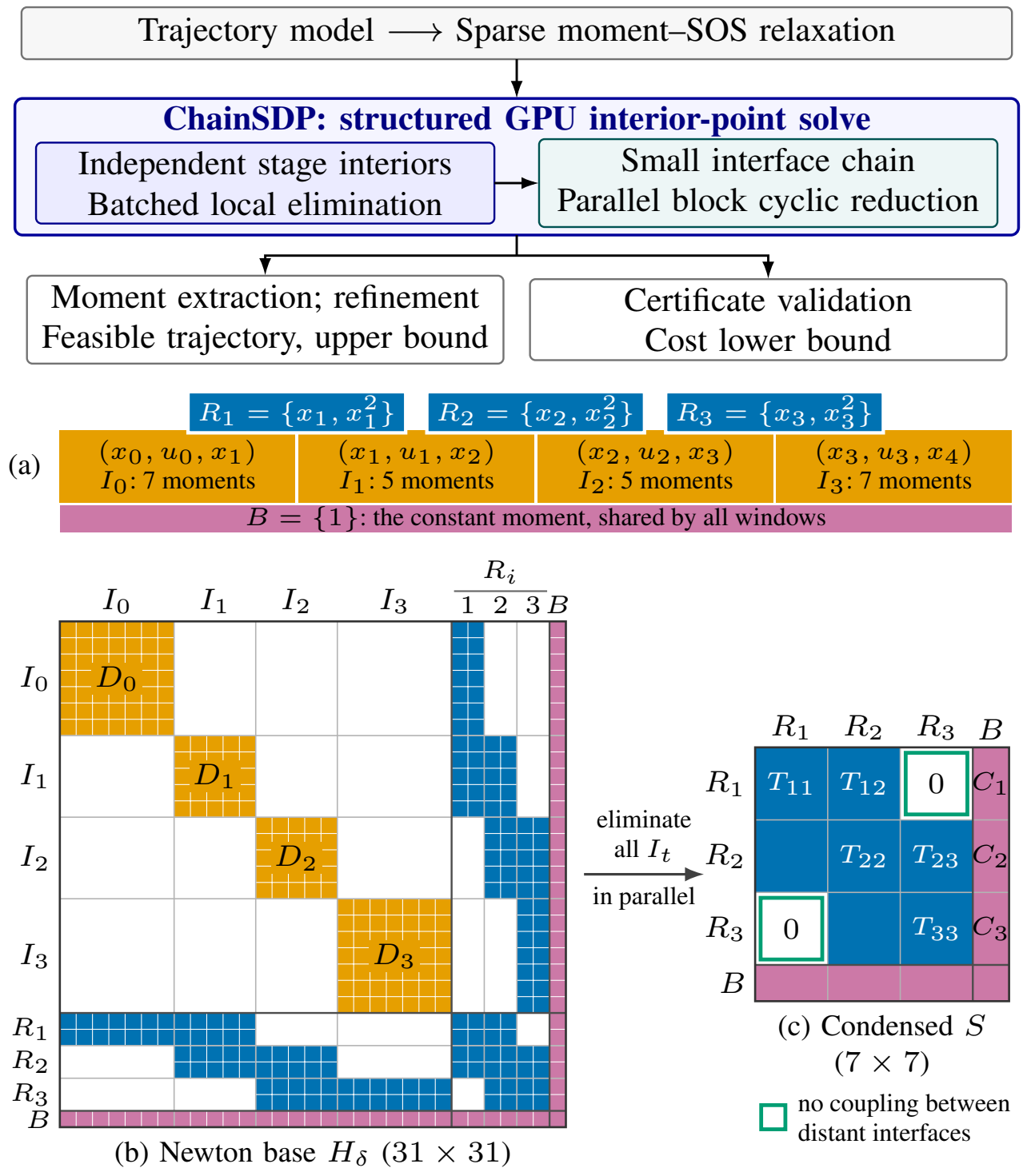
\begin{figure}[!t]
 \centering
 \input{figures/pipeline_overview}
 \par\vspace{6pt}
 \input{figures/newton_structure}
 \vspace{-2mm}
 \caption{\chainsdp{} in the certifiable trajectory-optimization pipeline
 (top), with Newton structure for four stages, scalar state and control,
 and $r=1$ (bottom).
 (a)~Stage interiors $I_t$, shared-state interfaces $R_i$, and constant
 border $B$.
 (b)~Colored cells mark possible nonzeros of the $31\times31$ sparse
 Newton base $H_\delta$; white cells are structural zeros.
 (c)~Parallel interior elimination leaves a $7\times7$ bordered
 block-tridiagonal system $S$, with $S[R_1,R_3]=0$.
 Block sizes are proportional within each matrix; $S$ is enlarged.
 The rank-one correction in~\eqref{eq:newtonbase} is not shown.
 Section~\ref{sec:example} details this example.}
 \label{fig:overview}
 \vspace{-6mm}
\end{figure}

We test this hypothesis through two contributions:
\begin{itemize}
\item \textbf{Theory.}
We show that shared-state monomials separate independent stage
interiors in the sparse Newton base. Under stage-local support and
positive definiteness, eliminating the interiors yields a
block-tridiagonal interface system with a global border.
With bounded block sizes and a fixed number of right-hand sides,
structured Newton solves require $O(N)$ work and $O(\log N)$
parallel depth for $N$ stages.

\item \textbf{Practice.}
We develop \chainsdp{}, a GPU interior-point solver combining GPU
Newton assembly, batched local factorization, and parallel block
cyclic reduction (Fig.~\ref{fig:overview}). Reusable execution plans,
full-operator residual checks, and a sparse-factorization fallback
support efficient solves and reliable Newton directions.
\end{itemize}
Initial experiments assess runtime and numerical accuracy as the
horizon grows on PushT, PushBox, and vehicle landing.
\chainsdp{} meets the reported $10^{-6}$ error threshold on all eleven
pushing instances, runs $11.1\times$ faster than MOSEK on PushBox at
$N=300$, and completes the largest landing instances where MOSEK
exhausts memory.

\textbf{Outline.}
Section~\ref{sec:setting} derives the Newton equations from the
trajectory model. Section~\ref{sec:example} establishes their temporal
structure and illustrates it with a four-stage example.
Section~\ref{sec:implementation} describes the GPU solver,
Section~\ref{sec:experiments} reports experiments, and
Section~\ref{sec:conclusion} discusses limitations and next steps.

\section{From Trajectory Optimization to Newton Equations}
\label{sec:setting}

Following \citet{teng2023convex,strom2024}, consider an $N$-stage trajectory optimization problem,
with states $x_t\in\mathbb R^{d_x}$ and controls
$u_t\in\mathbb R^{d_u}$:
\begin{equation}
 \begin{aligned}
 \min_{\{x_t\},\{u_t\}}\quad
 &\ell_N(x_N)+\sum_{t=0}^{N-1}\ell_t(x_t,u_t)\\
 \text{s.t.}\quad
 &x_0=x_{\mathrm{init}},\\
 &h_t(x_t,u_t,x_{t+1})=0,\\
 &g_t(x_t,u_t,x_{t+1})\geq0,\quad 0\leq t<N.
 \end{aligned}
 \label{eq:trajectory}
\end{equation}
Here $\ell_t$ and $\ell_N$ are polynomial stage and terminal costs,
$x_{\mathrm{init}}$ is the prescribed initial state, and the
polynomial vectors $h_t$ and $g_t$ encode dynamics and constraints.
Their scalar components are denoted by $h_{tk}$ and $g_{tj}$.
The initial-state equations $x_0-x_{\mathrm{init}}=0$
are included among $h_{0k}$.

Each stage uses the window $w_t=(x_t,u_t,x_{t+1})$ of dimension
$n_w=2d_x+d_u$. Adjacent windows share $x_{t+1}$.
Endpoint windows carry terminal costs and boundary conditions.

\textbf{Sparse moment--SOS relaxation.}
Let $r$ be the relaxation order and let $v_q(w_t)$ contain all
monomials in $w_t$ of total degree at most the nonnegative integer $q$.
For a multi-index $\alpha\in\mathbb Z_{\geq0}^{n_w}$,
$|\alpha|$ denotes its total degree and $w_t^\alpha$ its monomial.
Use local moments
$y^{(t)}=(y_\alpha^{(t)})_{|\alpha|\leq2r}$ and define
\[
 \mathcal L_t(p)=\sum_\alpha p_\alpha y_\alpha^{(t)}
 \quad\text{for}\quad
 p(w_t)=\sum_\alpha p_\alpha w_t^\alpha.
\]
The functional acts entrywise on polynomial vectors and matrices.
Set $a_{tj}=\lceil\deg(g_{tj})/2\rceil$ and
$b_{tk}=\deg(h_{tk})$,
and choose $r$ so that all costs have degree at most $2r$,
$r\geq a_{tj}$, and $2r\geq b_{tk}$.
For shared-state monomials, use
$\beta\in\mathbb Z_{\geq0}^{d_x}$ with the same total-degree convention.
The relaxation is
\begin{equation}
 \begin{aligned}
 \min_{\{y^{(t)}\}}\quad
 &\sum_{t=0}^{N-1}\mathcal L_t\!\left(\ell_t(x_t,u_t)\right)+\mathcal L_{N-1}\!\left(\ell_N(x_N)\right)\\
 \text{s.t.}\quad
 &\mathcal L_t(1)=1,\qquad \mathcal L_t(v_rv_r^\top)\succeq0,\\
 &\mathcal L_t(x_{t+1}^{\beta})
   =\mathcal L_{t+1}(x_{t+1}^{\beta}), \quad 1\leq|\beta|\leq2r,  \\
    &\mathcal L_t\!\left(
   g_{tj}v_{r-a_{tj}}v_{r-a_{tj}}^\top
   \right)\succeq0,\\
   &\mathcal L_t\!\left(h_{tk}v_{2r-b_{tk}}\right)=0.
 \end{aligned}
 \label{eq:sdp}
\end{equation}
The argument $w_t$ is suppressed in the local constraints, which
hold for $0\leq t<N$ and every applicable $j,k$.
The PSD constraints are the moment and inequality-localizing
constraints; the vector equalities impose the polynomial equalities.
The shared-moment equalities couple adjacent windows
for $0\leq t<N-1$.
All constraints are affine in the moments, so~\eqref{eq:sdp} is an SDP.
Its optimum lower-bounds the trajectory cost.
The moments initialize local refinement; feasible refined
trajectories supply upper bounds
\citep{teng2023convex,strom2024}.

\textbf{From local moments to the SOS dual.}
Let $\mathcal V_t$ contain the monomials in $w_t$ of degree at
most $2r$, viewed in the full trajectory variables.
Identifying shared moments gives one coordinate per monomial in
$\mathcal V=\bigcup_t\mathcal V_t$, hence $y\in\mathbb R^m$ with
$m=|\mathcal V|\leq N\binom{n_w+2r}{2r}$.
The constant has one coordinate and one normalization equation.
A monomial also denotes its coordinate index in $y$.
Reusing each shared coordinate across windows enforces the
shared-moment equalities exactly.

Index the moment and localizing matrices by $c$, with order $k_c$.
Their fixed symmetric coefficients $A_i^{(c)}\in\mathbb R^{k_c\times k_c}$ define
\begin{equation}
 \begin{aligned}
 \mathcal M_c(y)&=\sum_{i=1}^m y_iA_i^{(c)},\\
 [\mathcal A_c(X_c)]_i&=\langle A_i^{(c)},X_c\rangle.
 \end{aligned}
 \label{eq:momentmap}
\end{equation}
Here $\langle U,V\rangle=\operatorname{tr}(UV)$ for symmetric
matrices; $\mathcal A_c$ is the adjoint of $\mathcal M_c$.
Moment blocks have $k_c=\binom{n_w+r}{r}$, and the localizing
block of $g_{tj}$ has $k_c=\binom{n_w+r-a_{tj}}{r-a_{tj}}$.

Let $a\in\mathbb R^m$ collect the objective coefficients, so
\eqref{eq:sdp} minimizes $a^\top y$.
Write the remaining $n_{\mathrm{eq}}$ linear moment equations as
$E^\top y=b_{\mathrm{eq}}$, where
$E\in\mathbb R^{m\times n_{\mathrm{eq}}}$ and
$b_{\mathrm{eq}}\in\mathbb R^{n_{\mathrm{eq}}}$.
They impose the polynomial equalities and one normalization.
The dual SOS problem is
\begin{equation}
 \begin{aligned}
 \max_{\{X_c\},z}\quad &b_{\mathrm{eq}}^\top z\\
 \text{s.t.}\quad
 &\sum_c\mathcal A_c(X_c)+Ez=a,\qquad X_c\succeq0,
 \end{aligned}
 \label{eq:sosdual}
\end{equation}
where $X_c\in\mathbb S^{k_c}$ are Gram matrices and
$z\in\mathbb R^{n_{\mathrm{eq}}}$ contains unrestricted
multiplier coefficients. Thus $y$ is also the multiplier of
the SOS coefficient-matching equations.

\textbf{Interior-point equations.}
Introduce PSD slack matrices $Z_c$ for $\mathcal M_c(y)$.
Primal--dual IPMs apply Newton's method to perturbed optimality
conditions \citep{nt1997}:
\begin{equation}
 \begin{aligned}
 \sum_c\mathcal A_c(X_c)+Ez&=a,\qquad E^\top y=b_{\mathrm{eq}},\\
 Z_c&=\mathcal M_c(y),\qquad X_cZ_c=\mu\mathbf I_{k_c}.
 \end{aligned}
 \label{eq:perturbedkkt}
\end{equation}
Here $\mu>0$ is the target complementarity parameter and
$\mathbf I_k$ is the identity of order $k$.
At positive-definite iterates, Nesterov--Todd scaling uses
$W_c\succ0$ satisfying $W_cZ_cW_c=X_c$.
The affine residuals are
\[
 \begin{aligned}
 r_p&=a-\sum_c\mathcal A_c(X_c)-Ez,\\
 r_e&=b_{\mathrm{eq}}-E^\top y,\qquad
 R_c^d=\mathcal M_c(y)-Z_c.
 \end{aligned}
\]
The scaled Newton equations are
\begin{equation}
 \begin{aligned}
 \sum_c\mathcal A_c(\Delta X_c)+E\Delta z&=r_p,\\
 E^\top\Delta y&=r_e,\\
 \Delta Z_c-\mathcal M_c(\Delta y)&=R_c^d,\\
 \Delta X_c+W_c\Delta Z_cW_c&=R_c^\mu.
 \end{aligned}
 \label{eq:linearizednewton}
\end{equation}
For a centering step, $R_c^\mu=\mu Z_c^{-1}-X_c$;
predictor--corrector terms modify this known right-hand side.
Step lengths are chosen to preserve $X_c,Z_c\succ0$.

\textbf{From matrix directions to the Schur system.}
Set $K_c=R_c^\mu-W_cR_c^dW_c$.
The last two equations in~\eqref{eq:linearizednewton} give
\begin{equation}
 \Delta X_c=K_c-W_c\mathcal M_c(\Delta y)W_c.
 \label{eq:cone_elimination}
\end{equation}
Substituting into the coefficient equations yields
\begin{equation}
 H_{\mathrm{psd}}\Delta y-E\Delta z=\widehat r,
 \qquad E^\top\Delta y=r_e,
 \label{eq:schurfree}
\end{equation}
where $\widehat r=\sum_c\mathcal A_c(K_c)-r_p$ and
\begin{equation}
 (H_{\mathrm{psd}})_{ij}
 =\sum_c\operatorname{tr}
 \!\left(A_i^{(c)}W_cA_j^{(c)}W_c\right).
 \label{eq:newton}
\end{equation}
Each IPM iteration therefore assembles a Schur matrix, solves
for the multiplier directions, and recovers the matrix directions.
The $A_i^{(c)}$ are fixed, but $W_c$ changes with the iterate.
Even sparse coefficients can yield a dense Schur matrix:
$W_c$ couples coordinates occurring in the same PSD block
\citep{chordal2015}.

\textbf{The sparse Newton base.}
\chainsdp{} uses the auxiliary-cone representation of the free
multipliers described in Section~\ref{sec:implementation}.
Eliminating its directions produces a regularized Schur system
with a sparse base and a rank-one correction:
\begin{equation}
 \begin{aligned}
 \mathcal H_\delta\Delta y&=f,\qquad
 \mathcal H_\delta=H_\delta+qq^\top,\\
 H_\delta&=H_{\mathrm{psd}}+\eta^2EE^\top
                   +\delta\mathbf I_m\succ0.
 \end{aligned}
 \label{eq:newtonbase}
\end{equation}
Here $f\in\mathbb R^m$ is the resulting residual right-hand side;
$\eta$ and $q\in\mathbb R^m$ come from auxiliary-cone scaling,
and $\delta\geq0$ ensures positive definiteness.
The base has order $m$, compared with $\sum_c k_c(k_c+1)/2$
scalar Gram entries. For fixed local dimensions and $r$, $m$
grows at most linearly with $N$.
Each PSD block and each column of $E$ involves moments in one
temporal window. These fixed supports determine the possible
nonzeros of $H_\delta$ and lead to the partition in
Section~\ref{sec:example}.

\section{Temporal Structure of the Newton System}
\label{sec:example}

We retain shared-state moments as interfaces and the constant
moment as a global border. All remaining coordinates belong
to individual stages.
For $N\geq2$, set $B=\{1\}$ and
$R_i=\{x_i^\beta:1\leq|\beta|\leq2r\}$ for $1\leq i<N$.
Write $R=B\cup\bigcup_{i=1}^{N-1}R_i$ and
$I_t=\mathcal V_t\setminus R$ for $0\leq t<N$.
Each interface contains $P(d_x,r)-1$ coordinates, where
$P(d_x,r)=\binom{d_x+2r}{2r}$.
Square brackets select coordinate submatrices. Set
$D_t=H_\delta[I_t,I_t]$,
$F_t=H_\delta[I_t,R]$, and $H_{RR}=H_\delta[R,R]$.

The block $D_t$ acts on Newton directions of moments exclusive
to stage $t$. The block $F_t$ connects these directions to retained
shared moments, and $H_{RR}$ contains the couplings among retained
coordinates. Fixing retained directions separates the remaining
equations into independent stage systems.

\begin{proposition}[Temporal structure of the Newton system]
\phantomsection
\label{prop:temporal_structure}
Suppose $H_\delta\succ0$ and each PSD block and each column of
$E$ is supported within a single temporal window. Then
\begin{gather}
 H_\delta[I_s,I_t]=0\quad(s\neq t),\notag\\
 S:=H_{RR}-\sum_{t=0}^{N-1}F_t^\top D_t^{-1}F_t\succ0,
 \label{eq:condense}\\
 S[R_i,R_j]=0\quad(|i-j|>1),\notag\\
 m_{\mathrm{red}}
 =|R|=(N-1)\bigl(P(d_x,r)-1\bigr)+1.
 \label{eq:mred}
\end{gather}
\end{proposition}

\noindent\emph{Proof sketch.}
Every contribution to $H_\delta$ is supported within one window.
Thus each interior couples only to at most two consecutive
interfaces and $B$. Its Schur update has the same retained
support, so eliminating interiors cannot couple nonadjacent
interfaces. Positive definiteness follows from the Schur
complement of $H_\delta\succ0$. \qed

In the retained order $(R_1,\ldots,R_{N-1},B)$,
\begin{equation}
 S=\begin{bmatrix}T&C\\ C^\top&S_{BB}\end{bmatrix},
 \label{eq:border}
\end{equation}
where $T=S[R\setminus B,R\setminus B]$,
$C=S[R\setminus B,B]$, and $S_{BB}=S[B,B]$.
Thus $T$ is block tridiagonal and the constant border remains
in the system. The reduced order can be much smaller than $m$
because interface widths depend on the state dimension
$d_x$, rather than $n_w=2d_x+d_u$.

\textbf{A four-stage example.}
Figure~\ref{fig:overview} illustrates scalar states and controls with
four windows $w_t=(x_t,u_t,x_{t+1})$, $t=0,1,2,3$.
At relaxation order $r=1$, each window uses
$v_1(w_t)=(1,x_t,u_t,x_{t+1})^\top$.
Each local moment matrix has order four, with ten monomials of
degree at most two. Adjacent windows share $1,x_i,x_i^2$,
so merging shared moments gives $m=4\times10-3\times3=31$.

The interfaces are $R_i=\{x_i,x_i^2\}$ for $i=1,2,3$, and
$B=\{1\}$. The interior sizes are $7,5,5,7$, respectively.
For example, $I_1=\{u_1,u_1^2,x_1u_1,x_1x_2,u_1x_2\}$;
$I_2$ has the analogous monomials with indices shifted by one.
The endpoint interiors additionally contain $x_0,x_0^2$ and
$x_4,x_4^2$, respectively. Monomials index moment coordinates:
for example, $x_1^2$ indexes $y_{x_1^2}$.

Although $x_1$ and $x_2$ are shared states, their product
$x_1x_2$ occurs only in $w_1$ and belongs to $I_1$.
Interface membership requires sharing the whole monomial,
so mixed monomials can remain local to a single stage.

\textbf{Reading the Newton matrix.}
Figure~\ref{fig:overview}(b) orders the $31\times31$ base as
$(I_0,I_1,I_2,I_3,R_1,R_2,R_3,B)$.
The diagonal blocks $D_t$ have orders $7,5,5,7$; these are Newton
submatrices indexed by moments, whereas each local PSD moment
matrix has order four. Zero off-diagonal interior blocks show
independence. Each endpoint interior touches one interface;
each middle interior touches two consecutive interfaces.
All four can couple to the constant border.

\textbf{What elimination changes.}
Eliminating the four interiors leaves the $7\times7$ system in
Fig.~\ref{fig:overview}(c), ordered as $(R_1,R_2,R_3,B)$.
Write $T_{ij}=S[R_i,R_j]$ and $C_i=S[R_i,B]$.
These blocks have sizes $2\times2$ and $2\times1$, respectively,
while $S_{BB}$ is scalar.
With $F_{ti}=H_\delta[I_t,R_i]$ and
$H_{ij}=H_\delta[R_i,R_j]$, only $I_1$ updates the coupling
between $R_1$ and $R_2$:
\begin{equation}
 T_{12}=H_{12}-F_{11}^\top D_1^{-1}F_{12}.
 \label{eq:interface_update}
\end{equation}
Likewise, only $I_2$ updates $T_{23}$.
No interior touches both $R_1$ and $R_3$, so $T_{13}=0$:
condensation preserves the zero block highlighted in the figure.
Keeping $B$ as a border prevents it from creating fill between
nonadjacent interfaces.

The order-31 base solve thus reduces to four independent local
eliminations, an order-7 retained solve, and independent interior
back-substitutions. The reduced equations include each interior's
response, and back-substitution recovers the original directions
without altering the relaxation.

\section{Parallel Newton Solution on the GPU}
\label{sec:implementation}


We implement the local elimination, interface solve, and recovery
of Proposition~\ref{prop:temporal_structure} on the GPU.

\subsection{Newton assembly and global coupling}
To assemble~\eqref{eq:newton}, \chainsdp{} expands traces over
nonzero coefficient pairs or uses dense products according to
local cost. The free vector $z$ in~\eqref{eq:sosdual} is represented
with a zero-cost auxiliary scalar in a second-order cone,
giving~\eqref{eq:newtonbase}.
Sherman--Morrison handles the global $qq^\top$ term with one
additional base solve per iteration, separate from the
constant-moment border $B$ retained in the sparse base.

\begin{table}[!ht]
\centering
\caption{Serial complexity and ideal parallel depth
of the structured Newton solve.}
\label{tab:gpu_complexity}
\vspace{-1mm}
\small
\setlength{\tabcolsep}{5pt}
\begin{tabular}{@{}p{0.59\linewidth}cc@{}}
\toprule
\textbf{Operation}
& \textbf{Serial}
& \textbf{Parallel} \\
\midrule
Local factorization and local updates
& $O(N)$ & $O(1)$ \\

Block-tridiagonal factorization
& $O(N)$ & $O(\log N)$ \\

Interface and border solves
& $O(N)$ & $O(\log N)$ \\

Local interior recovery
& $O(N)$ & $O(1)$ \\

Rank-one solve and reductions
& $O(N)$ & $O(\log N)$ \\

\midrule
\textbf{Total structured Newton solve}
& $\boldsymbol{O(N)}$
& $\boldsymbol{O(\log N)}$ \\
\bottomrule
\end{tabular}
\vspace{-2mm}
\end{table}

\subsection{Local elimination and the interface solve}
The incidence check verifies that each interior touches at most
two consecutive interfaces and $B$, and that other retained
couplings join only equal or neighboring interfaces.
The accepted plan is reused across iterations.
Partial Cholesky \citep{cholmod2008}, with retained neighbors
ordered last, forms local Schur updates without explicitly
forming $D_t^{-1}F_t$.
Batched kernels factor independent interiors; repeated sparsity
patterns share symbolic supernodal plans, and CUDA graphs
reuse the kernel launch schedules across iterations.

Solves with $T$ for the right-hand sides and columns of $C$,
followed by a small border Schur solve, handle the border.
Dense Cholesky solves small interface systems; shrinking-active-set
block cyclic reduction handles long chains \citep{heller1976}.
Sparse cuDSS \citep{cudss} handles other systems and provides a
fallback. Numerical factors are reused for the predictor,
corrector, embedding, and rank-one right-hand sides, then
recomputed at the next IPM iterate.

\begin{figure*}[t]
 \centering
 \begin{minipage}[b]{0.32\textwidth}
  \centering
  \begin{minipage}[c][1.35in][c]{0.48\linewidth}
   \centering
   \includegraphics[width=\linewidth,height=1.35in,keepaspectratio]{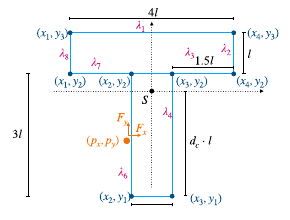}
  \end{minipage}\hfill
  \begin{minipage}[c][1.35in][c]{0.48\linewidth}
   \centering
   \includegraphics[width=\linewidth,height=1.35in,keepaspectratio]{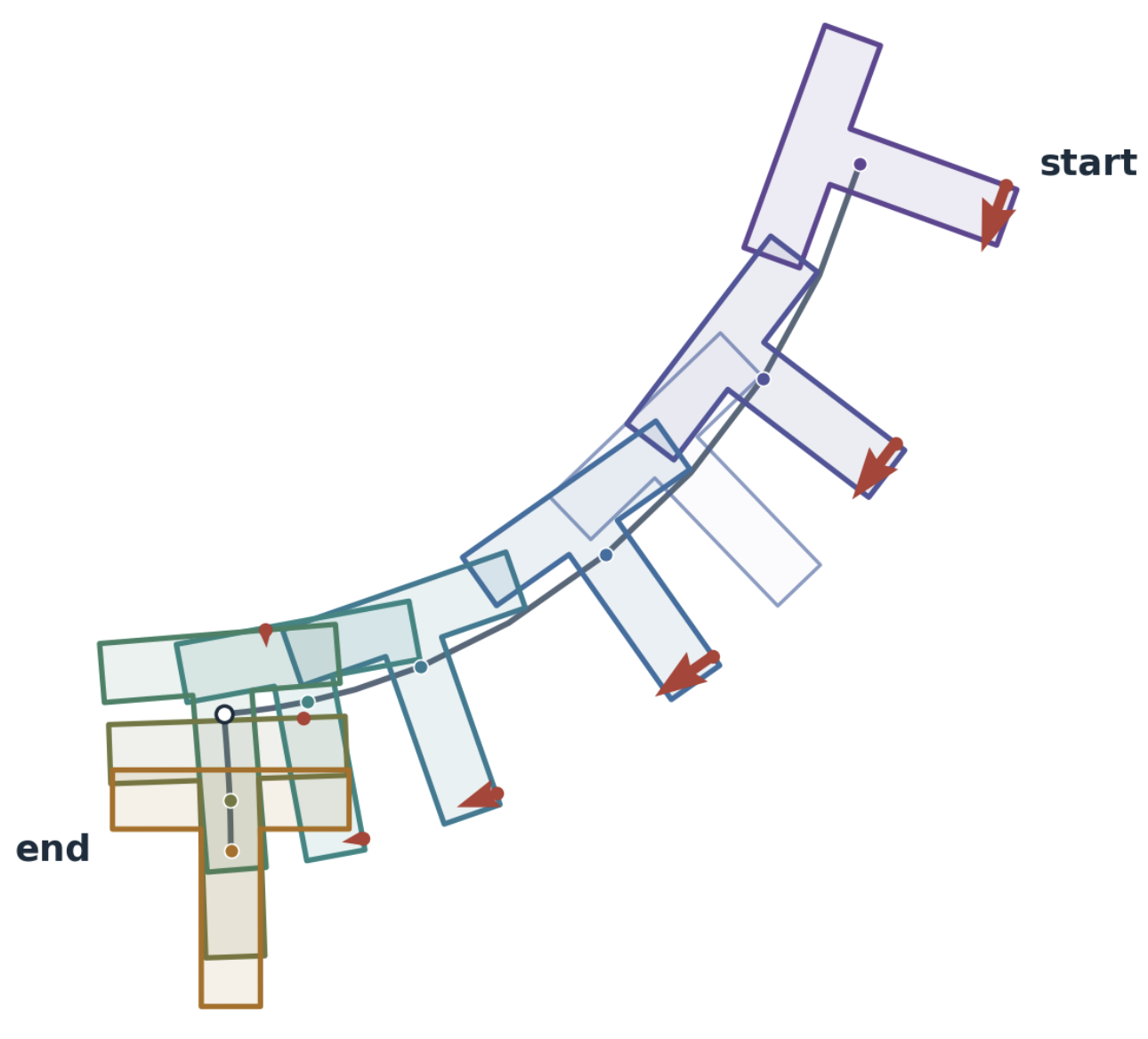}
  \end{minipage}\par\vspace{2pt}
  {\small (a) PushT}
 \end{minipage}\hfill
 \begin{minipage}[b]{0.32\textwidth}
  \centering
  \begin{minipage}[c][1.35in][c]{0.48\linewidth}
   \centering
   \includegraphics[width=\linewidth,height=1.35in,keepaspectratio]{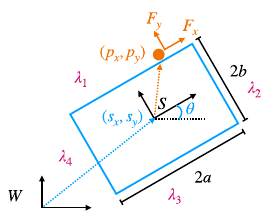}
  \end{minipage}\hfill
  \begin{minipage}[c][1.35in][c]{0.48\linewidth}
   \centering
   \includegraphics[width=\linewidth,height=1.35in,keepaspectratio]{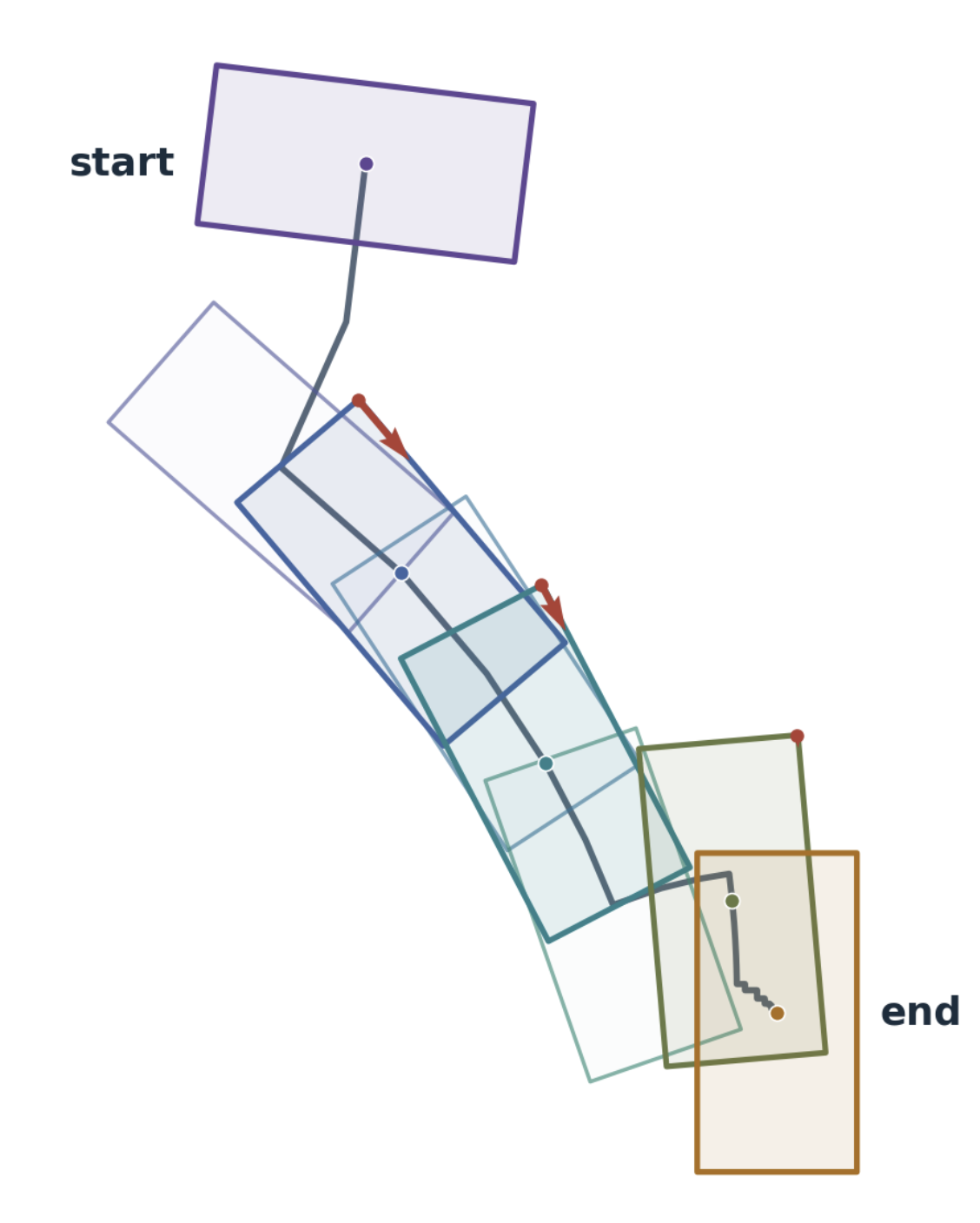}
  \end{minipage}\par\vspace{2pt}
  {\small (b) PushBox}
 \end{minipage}\hfill
 \begin{minipage}[b]{0.32\textwidth}
  \centering
  \begin{minipage}[c][1.35in][c]{0.48\linewidth}
   \centering
   \includegraphics[width=\linewidth,height=1.35in,keepaspectratio]{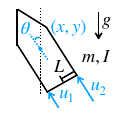}
  \end{minipage}\hfill
  \begin{minipage}[c][1.35in][c]{0.48\linewidth}
   \centering
   \includegraphics[width=\linewidth,height=1.35in,keepaspectratio]{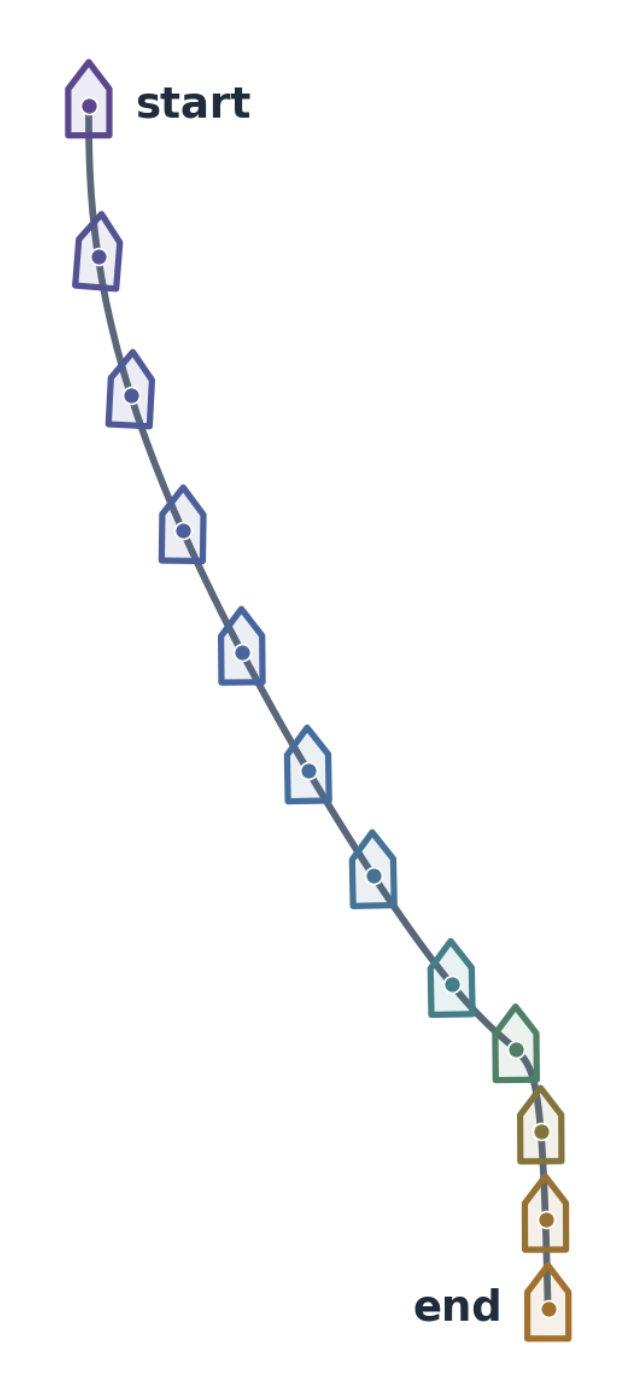}
  \end{minipage}\par\vspace{2pt}
  {\small (c) Vehicle landing}
 \end{minipage}
 \vspace{-2mm}
 \caption{Benchmark geometry: PushT and PushBox
 \citep[Fig.~9(c,b)]{spot2025};
 vehicle landing \citep[Fig.~3(c)]{strom2024}.
 Each pair shows the original geometry on the left and a trajectory on the right.}
 \label{fig:tasks}
 \vspace{-3mm}
\end{figure*}

\input{tables/benchmark_results}
\input{tables/vehicle_landing_results}

\subsection{Work, parallel depth, and numerical checks}
Table~\ref{tab:gpu_complexity} summarizes the work
and parallel depth of the main operations.
We assume $O(N)$ coefficient rows, bounded local
elimination fronts, bounded interface and border sizes,
and a fixed number of right-hand sides.
Under these assumptions, the local eliminations are
independent, while block cyclic reduction reduces
the number of active interface blocks geometrically.
The scalar border updates and rank-one dot products are accumulated
by parallel reductions of logarithmic depth.
Consequently, the structured numerical solve has
$O(N)$ total work and $O(\log N)$ parallel depth.
This is consistent with the bounded-width sparse-SDP analyses of
\citet{zhang2020,zhang2024}; here the temporal windows give an
explicit shared-monomial partition and a parallel solution plan.
The bound is per Newton solve and does not assume that the
number of IPM iterations is independent of $N$.

With $p_{\mathrm{hw}}$ processing units, the ideal execution time
per structured Newton solve is therefore
\begin{equation}
    T_{p_{\mathrm{hw}}} = O\left(\frac{N}{p_{\mathrm{hw}}}+\log N\right).
    \label{eq:gpu_complexity}
\end{equation}
This bound excludes setup, assembly, and scattering.
It applies to numerical elimination and solves.

Directions are checked against the full operator $\mathcal H_\delta$;
failed checks trigger cuDSS base factorization with the same
rank-one correction. Final SDP accuracy is verified separately.

\section{Experiments}
\label{sec:experiments}

We evaluate order-two relaxations of the three models in
Fig.~\ref{fig:tasks}.
PushT and PushBox use SPOT's quasi-static point-pusher models
with unilateral contact constraints \citep{spot2025}.
They have eight and four candidate contact modes, respectively,
and share the pose coordinates
$(\cos\theta,\sin\theta,s_x,s_y)$ between stages, where
$\theta$ is orientation and $(s_x,s_y)$ is position.
Vehicle landing follows STROM's planar spacecraft model:
two thrusts control an eight-state polynomial representation
under gravity, with position, velocity, and thrust bounds and
an upright, zero-velocity target \citep{strom2024}.

All experiments were conducted on a machine equipped with
two 48-core Intel Xeon Platinum 8469C processors,
512\,GB of RAM, and four NVIDIA H100 GPUs, each with
80\,GB of HBM3 memory.

Tables~\ref{tab:pusht}--\ref{tab:landing} compare
\chainsdp{}\footnote{Source code: \url{https://github.com/HongpeiLi/ChainSDP}},
MOSEK \citep{mosek}, and BRISK \citep{brisk}.
We report runtime, SDP error, and the estimated relative
suboptimality gap $\eta_g=|U-L|/(1+|U|+|L|)$ in percent
\citep{spot2025}.
For pushing, the lower bound $L$ is the dual objective value
of the SDP relaxation. For landing, we apply a trace
correction \citep[Eq.~(30)]{strom2024}.
We extract states and controls from its moment matrices,
average estimates of shared variables, and refine each
trajectory with IPOPT via TSSOS \citep{ipopt2006,tssos2021}.
We reevaluate costs and constraints in~\eqref{eq:trajectory}
and set $U$ to the lowest cost among trajectories with
maximum constraint violation below $10^{-6}$.
Within each task, we keep extraction methods and IPOPT
settings fixed across solvers and horizons.

\chainsdp{} achieves $\epsilon_{\max}<10^{-6}$ on all eleven
pushing instances. For PushT (Table~\ref{tab:pusht}), term
sparsity splits the moment matrices into smaller blocks, so we
use only SPOT's naive extraction. BRISK uses a $10^{-6}$
stopping tolerance.
At $N=80$, \chainsdp{} takes 9.0\,s and BRISK 50.4\,s.
Their estimates of $L$ differ by less than $10^{-6}$. The
refined trajectory costs, however, yield gaps of
$12.54\%$ and $9.71\%$, respectively. MOSEK takes 67.0\,s,
but refinement yields no feasible trajectory.

For PushBox and landing, we refine all three SPOT starts
(naive, robust, and ordered) and retain the lowest-cost feasible
trajectory.
Only \chainsdp{} meets the SDP tolerance on all six PushBox
instances (Table~\ref{tab:pushbox}).
Its gaps range from $0.0195\%$ to $0.1288\%$, with the
smallest at $N=300$. Here \chainsdp{} takes 19.0\,s versus
210.2\,s for MOSEK and 193.0\,s for BRISK. The time ratios
are $11.1$ and $10.2$ at the reported accuracies.

For vehicle landing (Table~\ref{tab:landing}), \chainsdp{}
achieves $\epsilon_{\mathrm{orig}}<2.5\times10^{-5}$ at all five
horizons. At $N=20,50,100$, the trajectory costs $U$ for
\chainsdp{} and MOSEK agree to six decimal places. At
$N=50$, differences in $L$ account for the gaps of $0.00440\%$
and $0.0283\%$, respectively. Over these three horizons,
MOSEK-to-\chainsdp{} ratios range from $4.8$ to $10.2$ for
solver time $t_{\mathrm{s}}$ and from $3.7$ to $7.1$ for total
time $t_{\mathrm{all}}$. At $N=150,200$, MOSEK exceeds its
memory limits, whereas \chainsdp{} completes in 126.6 and
175.9\,s with gaps of $0.0175\%$ and $0.00311\%$,
respectively. OOM entries report time to failure.




\section{Discussion and Conclusion}
\label{sec:conclusion}

We presented \chainsdp{}, a GPU interior-point solver for moment--SOS
relaxations of trajectory optimization, and examined our hypothesis
in both theory and practice.
Theoretically, we proved that eliminating stage interiors leaves a
bordered block-tridiagonal system, enabling $O(N)$ work and
$O(\log N)$ parallel depth with bounded block sizes and a fixed
number of right-hand sides.
In practice, \chainsdp{} exploits this structure through batched local
elimination and parallel block cyclic reduction.
Experiments on PushT, PushBox, and vehicle landing demonstrate
accurate SDP solutions and runtime and memory advantages at long
horizons. Together, these results support our hypothesis that
temporal chain sparsity enables GPU acceleration of interior-point
methods while retaining high solution accuracy.

\bibliographystyle{abbrvnat}
\bibliography{references}
\end{document}

%% file: figures/pipeline_overview.tex
\begin{tikzpicture}[
  x=1cm,y=1cm,
  font=\fontsize{8}{9.5}\selectfont,
  every node/.style={align=center,inner sep=2pt,outer sep=0pt},
  flow/.style={-{Latex[length=1.45mm,width=1mm]},line width=0.55pt},
  box/.style={draw=black!55,line width=0.45pt,rounded corners=1.3pt,
              fill=white,text width=3.65cm,minimum height=0.62cm}
]
  \node[box,fill=black!3,text width=8.05cm,minimum height=0.43cm]
    (model) at (0,0)
    {Trajectory model $\longrightarrow$ Sparse moment--SOS relaxation};

  \path[draw=blue!60!black,fill=blue!4,line width=0.65pt,
        rounded corners=1.8pt]
    (-4.15,-0.54) rectangle (4.15,-1.67);
  \node[font=\fontsize{8}{9.5}\selectfont\bfseries,
        text=blue!50!black] at (0,-0.73)
    {\chainsdp{}: structured GPU interior-point solve};
  \node[box,draw=blue!55!black,fill=blue!8,minimum height=0.57cm]
    (local) at (-2.08,-1.24)
    {Independent stage interiors\\Batched local elimination};
  \node[box,draw=teal!65!black,fill=teal!7,minimum height=0.57cm]
    (chain) at (2.08,-1.24)
    {Small interface chain\\Parallel block cyclic reduction};
  \draw[flow] (model.south) -- (0,-0.54);
  \draw[flow] (local.east) -- (chain.west);

  \node[box,text width=3.8cm,minimum height=0.67cm] (trajectory) at (-2.08,-2.37)
    {Moment extraction; refinement\\Feasible trajectory, upper bound};
  \node[box,text width=3.8cm,minimum height=0.67cm] (certificate) at (2.08,-2.37)
    {Certificate validation\\Cost lower bound};
  \draw[line width=0.55pt] (0,-1.67) -- (0,-1.84);
  \draw[flow] (0,-1.84) -| (trajectory.north);
  \draw[flow] (0,-1.84) -| (certificate.north);
\end{tikzpicture}

%% file: figures/newton_structure.tex
\begin{tikzpicture}[x=1cm, y=1cm, font=\fontsize{7}{8.4}\selectfont,
  every node/.style={inner sep=1pt, outer sep=0pt}]
  \definecolor{nsInterior}{HTML}{E69F00}
  \definecolor{nsInterface}{HTML}{0072B2}
  \definecolor{nsBorder}{HTML}{CC79A7}
  \definecolor{nsZero}{HTML}{009E73}
  \def\nsH{0.135}
  \def\nsS{0.30}
  \def\nsTiny{\fontsize{6}{7}\selectfont}

  \foreach \k/\n in {0/7, 1/5, 2/5, 3/7} {
    \pgfmathtruncatemacro{\kk}{\k+1}
    \fill[nsInterior] ({\k*1.975},0.98) rectangle ({\k*1.975+1.945},1.58);
    \node[align=center, font=\nsTiny] at ({\k*1.975+0.9725},1.28)
      {$(x_{\k},u_{\k},x_{\kk})$\\$I_{\k}$: \n\ moments};
  }
  \foreach \i in {1,2,3} {
    \filldraw[fill=nsInterface, draw=white, line width=0.8pt]
      ({\i*1.975-0.015-0.90},1.56) rectangle ({\i*1.975-0.015+0.90},1.90);
    \node[text=white, font=\nsTiny] at ({\i*1.975-0.015},1.73)
      {$R_{\i}=\{x_{\i},x_{\i}^2\}$};
  }
  \fill[nsBorder] (0,0.74) rectangle (7.87,0.96);
  \node[font=\nsTiny] at (3.935,0.85)
    {$B=\{1\}$: the constant moment, shared by all windows};
  \node[anchor=east] at (-0.12,1.28) {(a)};

  \foreach \fc/\ra/\rb/\ca/\cb in {
      nsInterior/0/7/0/7, nsInterior/7/12/7/12,
      nsInterior/12/17/12/17, nsInterior/17/24/17/24,
      nsInterface/0/7/24/26,   nsInterface/24/26/0/7,
      nsInterface/7/12/24/28,  nsInterface/24/28/7/12,
      nsInterface/12/17/26/30, nsInterface/26/30/12/17,
      nsInterface/17/24/28/30, nsInterface/28/30/17/24,
      nsInterface/24/28/24/28, nsInterface/26/30/26/30,
      nsBorder/30/31/0/31,     nsBorder/0/31/30/31}
    \fill[fill=\fc] ({\ca*\nsH},{-\ra*\nsH}) rectangle ({\cb*\nsH},{-\rb*\nsH});
  \draw[white, line width=0.2pt, step=\nsH] (0,{-31*\nsH}) grid ({31*\nsH},0);
  \foreach \k in {7,12,17,26,28} {
    \draw[black!30, line width=0.3pt] ({\k*\nsH},0) -- ({\k*\nsH},{-31*\nsH});
    \draw[black!30, line width=0.3pt] (0,{-\k*\nsH}) -- ({31*\nsH},{-\k*\nsH});
  }
  \foreach \k in {24,30} {
    \draw[black!70, line width=0.45pt] ({\k*\nsH},0) -- ({\k*\nsH},{-31*\nsH});
    \draw[black!70, line width=0.45pt] (0,{-\k*\nsH}) -- ({31*\nsH},{-\k*\nsH});
  }
  \draw[black!80, line width=0.5pt] (0,0) rectangle ({31*\nsH},{-31*\nsH});
  \foreach \k/\p in {0/3.5, 1/9.5, 2/14.5, 3/20.5} {
    \node[fill=nsInterior, inner sep=0.8pt] at ({\p*\nsH},{-\p*\nsH}) {$D_{\k}$};
    \node[anchor=south] at ({\p*\nsH},0.03) {$I_{\k}$};
    \node[anchor=east] at (-0.04,{-\p*\nsH}) {$I_{\k}$};
  }
  \draw[black!60, line width=0.4pt]
    ({24*\nsH+0.02},0.25) -- ({30*\nsH-0.02},0.25);
  \node[anchor=south, font=\nsTiny] at ({27*\nsH},0.28) {$R_i$};
  \foreach \i/\p in {1/25, 2/27, 3/29}
    \node[anchor=south, font=\nsTiny] at ({\p*\nsH},0.03) {$\i$};
  \node[anchor=south, font=\nsTiny] at ({30.5*\nsH},0.03) {$B$};
  \foreach \lab/\p in {R_1/25, R_2/27, R_3/29, B/30.5}
    \node[anchor=east, font=\nsTiny] at (-0.04,{-\p*\nsH}) {$\lab$};
  \node[anchor=north] at ({15.5*\nsH},{-31*\nsH-0.08})
    {(b) Newton base $H_\delta$ ($31\times31$)};

  \draw[-{Latex[length=1.6mm,width=1.2mm]}, line width=0.6pt, black!75]
    ({31*\nsH+0.15},{-15.5*\nsH}) -- (5.33,{-15.5*\nsH});
  \node[anchor=south, align=center, font=\nsTiny]
    at ({(31*\nsH+0.15+5.33)/2},{-15.5*\nsH+0.07}) {eliminate\\all $I_t$};
  \node[anchor=north, font=\nsTiny]
    at ({(31*\nsH+0.15+5.33)/2},{-15.5*\nsH-0.07}) {in parallel};

  \begin{scope}[shift={(5.75,{-15.5*\nsH+3.5*\nsS})}]
    \foreach \fc/\ra/\rb/\ca/\cb in {
        nsInterface/0/4/0/4, nsInterface/2/6/2/6,
        nsBorder/6/7/0/7,    nsBorder/0/7/6/7}
      \fill[fill=\fc] ({\ca*\nsS},{-\ra*\nsS}) rectangle ({\cb*\nsS},{-\rb*\nsS});
    \foreach \k in {2,4} {
      \draw[black!30, line width=0.3pt] ({\k*\nsS},0) -- ({\k*\nsS},{-7*\nsS});
      \draw[black!30, line width=0.3pt] (0,{-\k*\nsS}) -- ({7*\nsS},{-\k*\nsS});
    }
    \draw[black!70, line width=0.45pt] ({6*\nsS},0) -- ({6*\nsS},{-7*\nsS});
    \draw[black!70, line width=0.45pt] (0,{-6*\nsS}) -- ({7*\nsS},{-6*\nsS});
    \draw[black!80, line width=0.5pt] (0,0) rectangle ({7*\nsS},{-7*\nsS});
    \foreach \ra/\ca in {0/4, 4/0} {
      \draw[nsZero, line width=0.9pt]
        ({\ca*\nsS+0.045},{-\ra*\nsS-0.045})
        rectangle ({(\ca+2)*\nsS-0.045},{-(\ra+2)*\nsS+0.045});
      \node at ({(\ca+1)*\nsS},{-(\ra+1)*\nsS}) {$0$};
    }
    \foreach \lab/\x/\y in {T_{11}/1/1, T_{12}/3/1, T_{22}/3/3,
                            T_{23}/5/3, T_{33}/5/5}
      \node[text=white, font=\nsTiny] at ({\x*\nsS},{-\y*\nsS}) {$\lab$};
    \foreach \lab/\y in {C_1/1, C_2/3, C_3/5}
      \node[font=\nsTiny] at ({6.5*\nsS},{-\y*\nsS}) {$\lab$};
    \foreach \lab/\p in {R_1/1, R_2/3, R_3/5, B/6.5} {
      \node[anchor=south] at ({\p*\nsS},0.03) {$\lab$};
      \node[anchor=east] at (-0.04,{-\p*\nsS}) {$\lab$};
    }
    \node[anchor=north, align=center] at ({3.5*\nsS},{-7*\nsS-0.08})
      {(c) Condensed $S$\\($7\times7$)};
    \draw[nsZero, line width=0.9pt] (0.05,{-7*\nsS-0.86}) rectangle ++(0.2,-0.2);
    \node[anchor=west, align=left, font=\nsTiny] at (0.32,{-7*\nsS-0.96})
      {no coupling between\\distant interfaces};
  \end{scope}
\end{tikzpicture}

%% file: tables/benchmark_results.tex
\begin{table*}[t]
\centering
\begin{minipage}[t]{0.49\textwidth}
\centering
\caption{Solver comparison for PushT.}
\label{tab:pusht}
\vspace{-2.5mm}
\scriptsize
\setlength{\tabcolsep}{0.8pt}
\renewcommand{\arraystretch}{1.0}
\setlength{\aboverulesep}{1.1pt}
\setlength{\belowrulesep}{1.3pt}
\begin{tabular*}{\linewidth}{@{\extracolsep{\fill}}rrrrrrrrrr@{}}
\toprule
 & \multicolumn{3}{c}{\chainsdp{}}
 & \multicolumn{3}{c}{MOSEK}
 & \multicolumn{3}{c}{BRISK}\\
\cmidrule(r){2-4}\cmidrule(lr){5-7}\cmidrule(l){8-10}
$N$ & $t$ (s) & $\epsilon_{\max}$ & $\eta_g$ (\%)
    & $t$ (s) & $\epsilon_{\max}$ & $\eta_g$ (\%)
    & $t$ (s) & $\epsilon_{\max}$ & $\eta_g$ (\%)\\
\midrule
5 & 1.7 & $4.9\!\times\!10^{-7}$ & 22.50
    & 2.3 & ${2.2\!\times\!10^{-6}}^{\dagger}$ & 22.50
    & 1.5 & $6.9\!\times\!10^{-7}$ & 22.50\\
10 & 6.9 & $7.2\!\times\!10^{-7}$ & 28.76
    & 3.9 & ${2.5\!\times\!10^{-6}}^{\dagger}$ & 22.69
    & 3.0 & $3.3\!\times\!10^{-7}$ & 28.76\\
20 & 5.5 & $1.7\!\times\!10^{-7}$ & 15.23
    & 7.2 & ${3.1\!\times\!10^{-6}}^{\dagger}$ & --
    & 6.4 & $7.9\!\times\!10^{-7}$ & 18.03\\
50 & 7.4 & $9.7\!\times\!10^{-8}$ & 15.75
    & 16.2 & ${8.5\!\times\!10^{-5}}^{\dagger}$ & 12.63
    & 24.3 & $3.6\!\times\!10^{-7}$ & 15.62$^{*}$\\
80 & 9.0 & $8.1\!\times\!10^{-7}$ & 12.54
    & 67.0 & ${2.3\!\times\!10^{-5}}^{\dagger}$ & --
    & 50.4 & $6.6\!\times\!10^{-7}$ & 9.71\\
\bottomrule
\end{tabular*}
\end{minipage}\hfill
\begin{minipage}[t]{0.49\textwidth}
\centering
\caption{Solver comparison for PushBox.}
\label{tab:pushbox}
\vspace{-2.5mm}
\scriptsize
\setlength{\tabcolsep}{0.8pt}
\renewcommand{\arraystretch}{1.0}
\setlength{\aboverulesep}{1.1pt}
\setlength{\belowrulesep}{1.3pt}
\begin{tabular*}{\linewidth}{@{\extracolsep{\fill}}rrrrrrrrrr@{}}
\toprule
 & \multicolumn{3}{c}{\chainsdp{}}
 & \multicolumn{3}{c}{MOSEK}
 & \multicolumn{3}{c}{BRISK}\\
\cmidrule(r){2-4}\cmidrule(lr){5-7}\cmidrule(l){8-10}
$N$ & $t$ (s) & $\epsilon_{\max}$ & $\eta_g$ (\%)
    & $t$ (s) & $\epsilon_{\max}$ & $\eta_g$ (\%)
    & $t$ (s) & $\epsilon_{\max}$ & $\eta_g$ (\%)\\
\midrule
10 & 5.6 & $8.2\!\times\!10^{-8}$ & 0.1288
    & 8.2 & ${8.0\!\times\!10^{-6}}^{\dagger}$ & 0.1259
    & 5.7 & ${9.9}^{\dagger}$ & --\\
20 & 5.1 & $2.4\!\times\!10^{-7}$ & 0.1094
    & 13.9 & ${3.1\!\times\!10^{-6}}^{\dagger}$ & 0.0990
    & 11.3 & ${12.3}^{\dagger}$ & --\\
50 & 6.8 & $4.9\!\times\!10^{-7}$ & 0.0726
    & 24.2 & ${2.9\!\times\!10^{-6}}^{\dagger}$ & 0.0739
    & 15.3 & ${1.0}^{\dagger}$ & --\\
100 & 8.4 & $3.0\!\times\!10^{-7}$ & 0.0461
    & 49.3 & ${1.1\!\times\!10^{-5}}^{\dagger}$ & 0.1243$^{*}$
    & 39.6 & ${1.0}^{\dagger}$ & --\\
200 & 13.2 & $6.8\!\times\!10^{-7}$ & 0.0495$^{*}$
    & 109.8 & ${2.6\!\times\!10^{-5}}^{\dagger}$ & 0.0893$^{*}$
    & 115.8 & ${6.5}^{\dagger}$ & --\\
300 & 19.0 & $9.5\!\times\!10^{-7}$ & 0.0195
    & 210.2 & ${2.4\!\times\!10^{-5}}^{\dagger}$ & 0.0744$^{*}$
    & 193.0 & ${7.1}^{\dagger}$ & --\\
\bottomrule
\end{tabular*}
\end{minipage}
\par\vspace{2pt}
\begin{minipage}{\linewidth}
\scriptsize
$^{\dagger}$ SDP error above $10^{-6}$. The gap is diagnostic.
$^{*}$ Feasible at the IPOPT iteration limit.
A dash indicates that a feasible trajectory or a reliable lower bound was unavailable.
\par
Times in Tables~\ref{tab:pusht}--\ref{tab:landing} exclude trajectory recovery
and refinement.
\end{minipage}
\vspace{-4mm}
\end{table*}

%% file: tables/vehicle_landing_results.tex
\begin{table}[t]
\centering
\caption{Solver comparison for vehicle landing.}
\label{tab:landing}
\vspace{-2.5mm}
\scriptsize
\setlength{\tabcolsep}{0.8pt}
\renewcommand{\arraystretch}{1.0}
\setlength{\aboverulesep}{1.1pt}
\setlength{\belowrulesep}{1.3pt}
\begin{tabular*}{\linewidth}{@{\extracolsep{\fill}}rrrrrrrrr@{}}
\toprule
 & \multicolumn{4}{c}{\chainsdp{}}
 & \multicolumn{4}{c}{MOSEK}\\
\cmidrule(r){2-5}\cmidrule(l){6-9}
$N$ & $t_{\mathrm{s}}$ (s) & $t_{\mathrm{all}}$ (s)
    & $\epsilon_{\mathrm{orig}}$ & $\eta_g$ (\%)
    & $t_{\mathrm{s}}$ (s) & $t_{\mathrm{all}}$ (s)
    & $\epsilon_{\mathrm{orig}}$ & $\eta_g$ (\%)\\
\midrule
20 & 14.2 & 24.2 & $1.4\!\times\!10^{-5}$ & $8.55\!\times\!10^{-3}$
    & 144.3 & 153.8 & $1.0\!\times\!10^{-7}$ & $6.93\!\times\!10^{-5}$\\
50 & 32.0 & 45.8 & $6.7\!\times\!10^{-6}$ & $4.40\!\times\!10^{-3}$
    & 153.4 & 169.0 & $4.5\!\times\!10^{-5}$ & $2.83\!\times\!10^{-2}$\\
100 & 67.9 & 102.2 & $1.6\!\times\!10^{-5}$ & $1.12\!\times\!10^{-2}$
    & 689.0 & 721.6 & $5.0\!\times\!10^{-6}$ & $3.43\!\times\!10^{-3}$\\
150 & 91.8 & 126.6 & $2.4\!\times\!10^{-5}$ & $1.75\!\times\!10^{-2}$
    & 286.2 & 557.0 & $\mathrm{OOM}_{77}$ & --\\
200 & 120.1 & 175.9 & $4.2\!\times\!10^{-6}$ & $3.11\!\times\!10^{-3}$
    & 752.6 & 1296.0 & $\mathrm{OOM}_{128}$ & --\\
\bottomrule
\end{tabular*}
\par\vspace{2pt}
\raggedright
The target SDP error is $10^{-4}$. OOM subscripts give memory limits in GiB.\par
\vspace{-3mm}
\end{table}